\documentclass[a4paper, 10pt, twocolumn, twoside]{article}

\usepackage{loadguiding}

\usepackage{lscape}

\usepackage{hologo}

\usepackage{array}

\usepackage{xurl}

\usepackage{tabularx}

\usepackage{booktabs}

\usepackage{booktabs}

\usepackage{graphicx} 

\usepackage{makecell}

\usepackage{multirow}

\usepackage[normalem]{ulem}

\usepackage{url}

\usepackage{hyperref}

\usepackage{dblfloatfix}

\newcolumntype{Y}{>{\centering\arraybackslash}X}

\begin{document}

\linespread{0.5}

\setlength{\parskip}{0.5em}

\title{Autonomous Guiding of Crane-Suspended Loads Using a General-Purpose Mobile Robot during Transport and Placement}

\author{Seongju Jang$^{a,\dagger}$, Jinsik Park$^{b,\dagger}$, SangHyun Lee$^{c}$}

\affiliation{
\parbox{1\linewidth}{
\raggedright
$^a$Ph.D. Student, Department of Civil and Environmental Engineering, University of Michigan, 2350 Hayward St, Ann Arbor, MI 48109, E-mail: jseongju@umich.edu\\
$^b$Ph.D. Student, Department of Civil and Environmental Engineering, University of Michigan, 2350 Hayward St, Ann Arbor, MI 48109, E-mail: pjinsik@umich.edu\\
$^c$Robert B. Harris Collegiate Professor, Department of Civil and Environmental Engineering, University of Michigan, 2350 Hayward St, Ann Arbor, MI 48109, E-mail: shdpm@umich.edu (corresponding author)\\
$^\dagger$These authors contributed equally to this work.
}
}

\maketitle 
\thispagestyle{fancy} 
\pagestyle{fancy}

\begin{abstract}
Although crane automation has been widely studied, load guiding, which is essential for collision-free transportation and accurate placement of suspended loads, still largely relies on manual labor. This increases safety risks and ties up workers in crane operations, limiting productivity gains from automation. To address these challenges, we propose a planning and control framework for autonomous load guiding using a general-purpose mobile robot. It covers the entire load guiding process, including path planning, guiding during transportation, and final placement. We tested the framework in Isaac Sim and a physical robot setup using a quadruped robot and a robotic arm emulating a crane, conducting 24 trials in each. Testing with the physical robot setup demonstrated accurate load guiding, achieving yaw errors of 2.08° during movement and 1.10° at final placement. We contribute to crane automation by demonstrating how a general-purpose mobile robot can automate load guiding, a task typically performed manually.
\end{abstract}


\section{Introduction}
\label{sec:Introduction}

Cranes are essential construction equipment used to transport heavy materials, equipment, and prefabricated components to designated locations \cite{ref_1,ref_2}. According to estimates reported by the Occupational Safety and Health Administration (OSHA) in 2024, 115,829 cranes are used, and 1,111,343 hoisting jobs are performed annually in the U.S. construction industry \cite{ref_3}. The importance of cranes on construction sites is expected to remain high or even increase in the future. The prefabrication and modular construction market is projected to grow at a compound annual growth rate of 4.5\% through 2029 \cite{ref_4,ref_5}. In prefabricated and modular construction, cranes play a critical role in lifting and positioning heavy components during assembly \cite{ref_2}. Cranes play an important role in construction today and are expected to remain important in the future.

Automating cranes to improve the productivity of crane operations and reduce labor demand has been a focus of many studies \cite{ref_6,ref_7, ref_8, ref_9}. These studies have enabled cranes to automatically transport loads along defined paths \cite{ref_8}. However, load guiding, a critical aspect of crane operations, remains relatively underexplored. In cranes, loads are suspended by cables, making it difficult to control their orientation and precise placement using crane actuators alone, while external forces such as wind can induce unintended rotation and sway during transport \cite{ref_10,ref_11}. Load guiding is a critical operation that ensures crane-suspended loads are transported without collisions and accurately positioned at designated locations. On construction sites, suspended load guiding is typically performed manually by workers who pull ropes (i.e., taglines) attached to the load or physically push it \cite{ref_12,ref_13}.

Manual load guiding presents two major challenges. First, it poses significant safety risks to workers \cite{ref_10,ref_14}. Despite strict safety regulations governing crane operations, 297 workers died in crane-related occupational incidents in the U.S. between 2011 and 2017 \cite{ref_15}. Workers involved in manual load guiding are exposed to these hazards because their tasks require them to work in proximity to suspended loads, where unexpected load movements, rigging failures, or falling objects can result in serious injury or death \cite{ref_10, ref_14, ref_16, ref_17}. OSHA has also reported accidents directly associated with tagline handling during load guiding, including workers becoming entangled in taglines, being lifted into the air, or falling \cite{ref_18,ref_19}. Second, manual load guiding requires substantial skilled labor \cite{ref_20}. Depending on the size of the load, as many as four to six workers, including up to two workers at each end of the load and one signal person, may be continuously involved in load guiding \cite{ref_14,ref_20}. This labor demand limits crane productivity regardless of whether the crane itself is automated.

Previous studies have investigated the use of specialized equipment for suspended load control \cite{ref_11,ref_14, ref_21}. Several works have introduced specialized devices mounted on the crane hook that employ active control mechanisms, such as gyroscopes or propulsion fans, to adjust the orientation and stabilize suspended loads \cite{ref_11,ref_14, ref_21}. However, the installation of specialized load control equipment may limit operational flexibility and economic feasibility on construction sites, as dedicated equipment must be purchased and installed solely for load guiding. Unlike environments where cranes operate continuously within fixed areas, such as port facilities, construction sites often rely on different cranes from multiple contractors as construction progresses \cite{ref_22}. Load lifting may also be performed on an ad hoc basis using alternative equipment, such as excavators \cite{ref_23}. Thus, it is difficult to cover all load-guiding operations on construction sites with specialized equipment, with manual load guiding still being a common practice.

General-purpose mobile robots, such as quadruped robots, which are increasingly deployed across various industries, have the potential to autonomously perform load-guiding tasks without dedicated load-guiding equipment \cite{ref_24}. Robot mobility enables load guiding during transport and placement at multiple locations across the site \cite{ref_10}. In addition, their force-enduring capacity could enable human-like tagline-based load guiding \cite{ref_25}. However, the use of mobile robots to guide crane-suspended loads remains largely unexplored. Several studies have investigated load towing using mobile robots, but their approaches are not directly applicable to crane load guiding \cite{ref_25}. In robotic guiding of crane-suspended loads, the crane primarily controls load translation, while mobile robots regulate load orientation and fine positioning, requiring a feedback control strategy that accounts for both this division of roles and the simultaneous motion of the load and the robots. Furthermore, the suspended nature of the load and the pulling-only characteristics of taglines make the load susceptible to oscillations, necessitating strategies for oscillation suppression. A distinct consideration for the final lowering phase is also required to achieve greater precision \cite{ref_10}. Therefore, a tailored robot planning and control strategy that addresses these requirements of crane load guiding is needed.

This study proposes a planning and control framework for autonomous crane-suspended load guiding through the coordinated operation of an autonomous crane and a general-purpose mobile robot. Specifically, accounting for the constraint that taglines can only transmit tensile forces, the framework aims to plan a collision-free path for the suspended load, guide the load along the path while tracking the planned orientation, and achieve precise placement at the target location. We organize the proposed framework into three main components. First, a load path specifying both position and orientation is planned considering site obstacles and the operational constraints of the mobile robot. Second, the load is guided by a dual-loop feedback structure that determines the robot’s towing position and direction, while suppressing oscillations. Third, stepwise lowering control based on load position and orientation errors ensures precise final placement. The proposed framework was tested in both Isaac Sim and a physical robot setup, using a quadruped robot and an industrial robotic arm to emulate crane operations. A total of 24 trials were conducted in each environment with varying target locations, load weights, and obstacle configurations. In both environments, load position and orientation errors were recorded during transportation and at the final target location. The proposed framework can help reduce the safety risks and labor requirements associated with crane load guiding by reducing the need for workers to manually guide suspended loads.

\section{Literature Review}
\label{sec:LiteratureReview}

\subsection{Existing approaches to crane-suspended load guiding}

Crane automation has been widely investigated through path planning and motion control approaches for its operations \cite{ref_7}. Path-planning methods have focused on generating collision-free lifting paths by considering both the position and orientation of loads in congested environments \cite{ref_26}, while motion-control methods have enabled cranes to follow planned trajectories and suppress suspended-load sway \cite{ref_27}. However, conventional crane hooks typically rotate freely and lack a built-in rotational drive mechanism \cite{ref_11}. As a result, most cranes do not have the ability to actively control load orientation against external disturbances, such as wind, or to precisely adjust load position during transport and placement. Therefore, even with automated crane motion, load guiding remains a distinct and essential task for controlling the orientation and fine positioning of suspended loads.

To enable active control of suspended loads, previous studies have explored several devices and mechanisms for applying controlled forces and moments. One approach uses winches installed at fixed locations to regulate the tension or length of taglines attached to the load. This approach has been employed to suppress load sway during offshore lifting operations \cite{ref_28} and control the orientation of wind turbine blades during installation \cite{ref_29}. However, the range of forces and moments that can be applied to the load is constrained by the locations of the towing devices and the cable arrangement \cite{ref_30,ref_31}. Another approach uses specialized devices mounted on or suspended below the crane hook to control load orientation. These devices employ different actuation mechanisms, including motorized hooks with gyroscopic dampers \cite{ref_11}, momentum wheels \cite{ref_10}, electrically driven propellers \cite{ref_21}, and a combination of rotors and a momentum wheel \cite{ref_14}. Some of these technologies have also been incorporated into commercial load-guiding systems, such as the Roborigger AR15 \cite{ref_32} and the Verton SpinPod 7.5 \cite{ref_33}. Despite these advances, reliance on specialized equipment can impose additional costs and limit operational flexibility on construction sites, where lifting equipment and work locations frequently change.

Previous studies have also explored the use of robots to guide suspended loads by leveraging the complementary capabilities of cranes and robots. In these approaches, the crane supports the weight of the load while robots adjust its position and orientation, enabling robots with limited payload capacities to manipulate heavy components. Robotic arms have been employed to precisely place heavy blocks suspended from cranes \cite{ref_34} and to adjust the position and orientation of prefabricated components after they have been transported to the vicinity of their installation locations \cite{ref_35,ref_36}. These approaches primarily focus on using robots stationed at installation points to align and place components. This requires setting up robots for each placement and limits their ability to guide the load during transport. One recent study has explored the integration of robotic arms with mobile platforms, although it also focuses primarily on component placement, with limited consideration of autonomously guiding the load during transport \cite{ref_37}.

In summary, existing approaches to automating load guiding have relied on dedicated equipment or devices often deployed at fixed locations. This reliance can limit operational flexibility across varying site conditions and hinder continuous load guiding as the load moves through the workspace. To address these limitations, general-purpose mobile robots offer a promising alternative, as they can move with the suspended load and apply pulling forces through taglines throughout the entire crane operation, from initial lifting through transportation to final lowering.

\subsection{Cable-based load transportation and manipulation using mobile robots}

Beyond crane-specific research, previous studies have explored how multiple robots or Unmanned Aerial Vehicles (UAVs) can carry a shared suspended load that exceeds the transport capacity of a single robot \cite{ref_25,ref_38}. In these systems, each robot’s motion and the force it applies can change how the shared load moves, which in turn affects how the other robots move \cite{ref_38,ref_39}. Coordination is therefore needed to achieve the desired load movement while respecting the capabilities of individual robots. 

In particular, cable-based transportation allows existing robot platforms to use their mobility to apply forces to loads even when the robots are positioned at a distance from them. However, controlling load motion through cables poses challenges because cables can only transmit tensile forces, and the resulting motion depends on the dynamic coupling between the robots and the load \cite{ref_40}. These challenges have motivated several planning and control strategies. For aerial transportation, studies have coordinated robot motion and cable forces through tension allocation and model predictive control \cite{ref_41,ref_42}. Formation control with disturbance compensation and online trajectory planning have also been used to address robot–load interactions \cite{ref_42,ref_43}. Cable-based coordination has also been demonstrated with multiple quadrupedal robots, jointly planning robot and load trajectories with slack–taut cable transitions to navigate narrow spaces \cite{ref_25}. 

Studies of cooperative transportation show how teams of robots can coordinate their motion and cable forces to move a shared load. While these studies provide a foundation for controlling a shared load through cable tension, their methods are not directly applicable to crane load guiding, where the crane and mobile towing robot have distinct roles and capabilities. The crane can lift and transport heavy loads but has limited control over their orientation, while the mobile robot can precisely adjust the load’s yaw and position through a tagline within the limits of its pulling force. The crane and the mobile robot must fulfill their distinct control roles while coordinating their actions in real time throughout load guiding. Furthermore, load guiding requires specialized control and planning strategies, particularly during lowering, when the robot must make precise adjustments to the load and synchronize its actions with the crane to achieve accurate placement. Mobile robot planning and control strategies that account for the unique characteristics of crane load guiding are therefore needed.

\section{Planning and Control Framework for Mobile Robot-based Crane Load Guiding }
\label{sec:Framework}

\begin{figure*}[!t]
\centering
\includegraphics[width=1.0\textwidth]{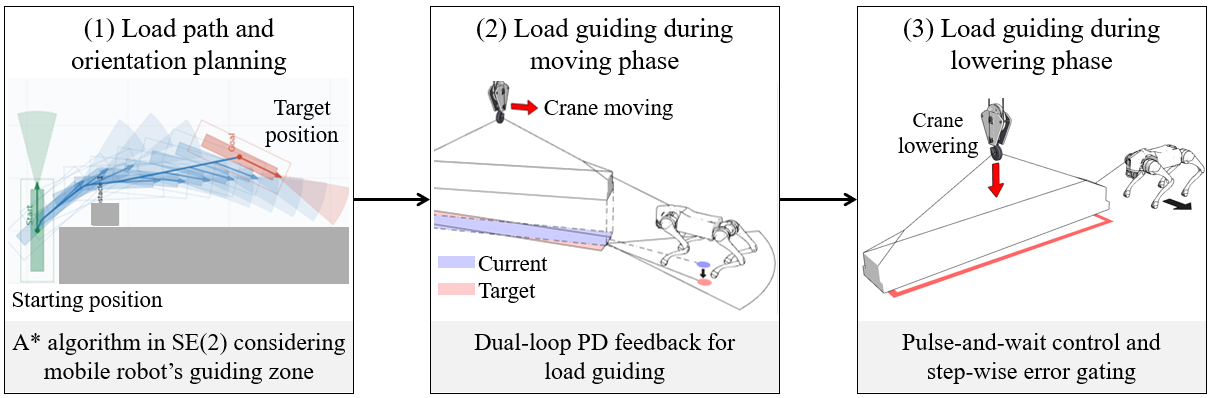}
\caption{Planning and control framework for autonomous load guiding using a mobile robot}
\label{fig_1}
\end{figure*}

We propose a planning and control framework for a general-purpose mobile robot to guide crane-suspended loads along collision-free paths with planned orientations and achieve precise placement at the target pose in coordination with an autonomous crane. The proposed framework leverages the complementary capabilities of a crane and a mobile robot to mainly control the translation and orientation of the suspended load. Although a crane can transport a suspended load along a planned path, it has limited ability to control the load’s orientation during transport and placement. Deviations in load yaw (i.e., orientation in the horizontal plane) can cause collisions with surrounding objects during transport or substantial positioning errors at the target location. Accordingly, the crane mainly controls the translational motion of the load, while the mobile robot mainly regulates its yaw by applying pulling forces through a tagline. 

The proposed planning and control framework consists of three main components as illustrated in Figure ~\ref{fig_1}. The first component, planning, generates a collision-free translational path and the corresponding desired load yaw along the path, accounting for the robot’s guiding zone. The second component, load guiding during the moving phase, uses dual-loop proportional–derivative (PD) feedback tailored to load guiding to control the robot and align the load’s yaw with the planned yaw as it moves along the path. Finally, load guiding during the lowering phase employs a pulse-and-wait strategy with stepwise error gating to reduce placement errors. The three components are described in detail in Sections 3.1–3.3. In this study, we demonstrated the proposed framework using a quadruped robot, one of the more widely adopted types of general-purpose mobile robots on construction sites, with demonstrated capability to withstand external forces \cite{ref_24,ref_44}. However, the control approach is designed for use with a range of mobile robots, allowing for the potential extension of the framework to other platforms.

\begin{figure*}[!t]
\centering
\includegraphics[width=1.0\textwidth]{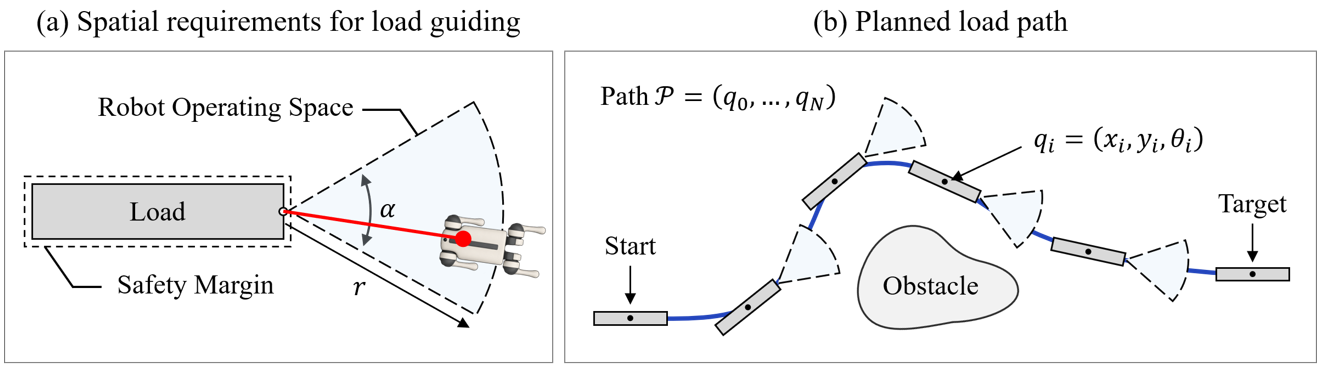}
\caption{Load path planning considering the spatial requirements of the load and mobile robot}
\label{fig_2}
\end{figure*}

\subsection{Load path planning}

The load path planner aims to generate a feasible path from an initial load pose to a target load pose. While existing crane lift path planning approaches focus on generating collision-free lifting paths \cite{ref_7,ref_26}, load path planning in the proposed framework must also accommodate the spatial requirements of robotic load guiding. Since the mobile robot adjusts its position in response to load orientation errors during feedback control, the planner considers the operating space required for such adjustments rather than prescribing a fixed robot trajectory. The planner also seeks to minimize unnecessary load translation and rotation to improve the efficiency of load guiding.

We formulate the load path planning problem in a planar configuration space, 
$SE(2)$, to jointly plan the horizontal position and orientation of the 
suspended load. In load path planning, the rotational freedom of suspended 
loads increases the range of feasible paths in congested environments \cite{ref_26}. 
Moreover, in our load guiding approach, the crane and mobile robot primarily 
control load translation and rotation, respectively, allowing the direction 
of load translation to vary independently of its orientation. To leverage 
this flexibility, our planner allows simultaneous translation and rotation 
by exploring combinations of both motions. Each load configuration $q$ is 
defined by the horizontal position $(x,y)$ of the load center and its yaw 
orientation $\theta$, and the load path $\mathcal{P}$ consists of a sequence of 
configurations connecting the initial and target load poses 
(Eq.~\ref{eq:load_path}).

\begin{equation}
\label{eq:load_path}
q = (x,y,\theta) \in SE(2), \qquad
\mathcal{P} = (q_0,q_1,\ldots,q_N)
\end{equation}

\begin{figure*}[!b]
\centering
\includegraphics[width=1.0\textwidth]{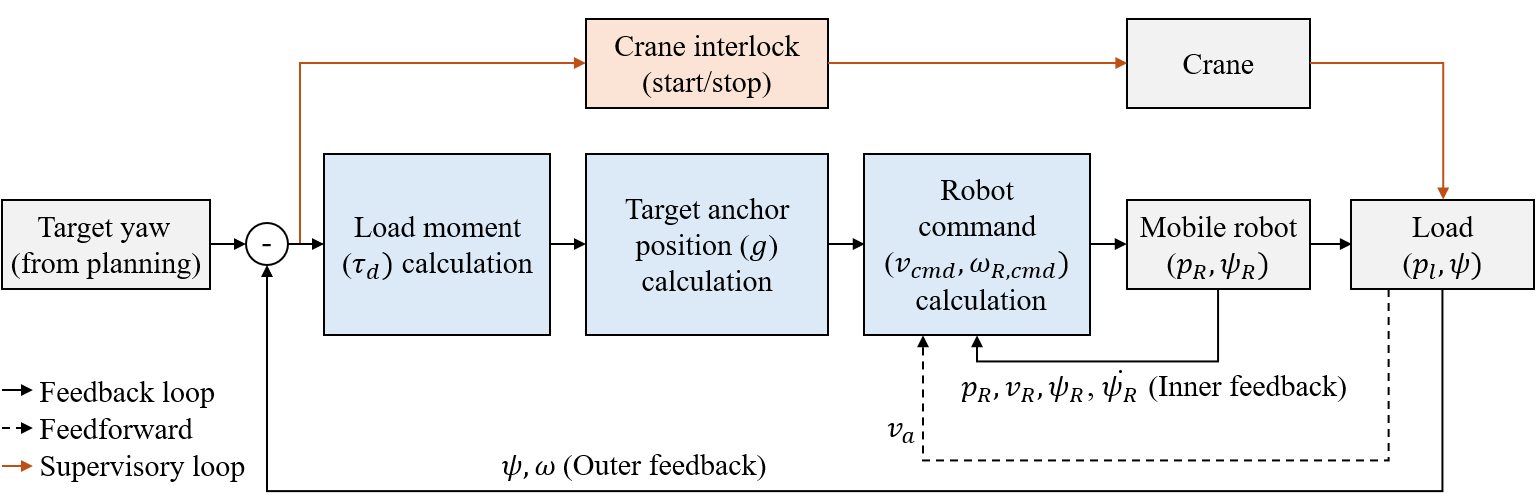}
\caption{Dual-loop PD controller for load guiding}
\label{fig_3}
\end{figure*}

To determine the feasibility of each load configuration, we consider the 
spatial regions occupied by the suspended load and required for the mobile 
robot to perform load guiding, as illustrated in Figure ~\ref{fig_2}(a). The load is 
represented by its planar footprint with an additional safety margin to 
accommodate potential deviations from the planned path during load guiding. 
The operating space of the mobile robot is represented by a sector-shaped 
region extending from the tagline attachment point. The radius and angular 
range of the sector are geometric parameters that characterize the towing 
distance and the range of pulling directions. The planner uses this geometric 
model to check for collisions with surrounding obstacles at each load 
configuration and during transitions. To avoid unnecessarily restricting the 
set of feasible paths, we set the angular range of the robot's operating 
space to $\pm 15^\circ$ during path planning and expanded it to $\pm 30^\circ$ 
for additional collision checks only when approaching sharp turns based on 
the curvature. In our testing, this curvature threshold was empirically set 
to $1.3\,\mathrm{m}^{-1}$ considering the mobile robot's lateral movement speed.

To search for a load path that satisfies the defined spatial constraints, 
we employ an $A^*$ search algorithm in the $SE(2)$ configuration space 
\cite{ref_45}. The algorithm incrementally explores collision-free 
configurations and transitions to find a path connecting the initial 
and target load poses while minimizing the cost function defined in 
Eq.~\ref{eq:cost_function}.

\begin{equation}
\label{eq:cost_function}
J(\mathcal{P}) = w_t C_t + w_r C_r + w_c C_c
\end{equation}

$C_t$, $C_r$, and $C_c$ represent the cumulative costs associated with 
load translation, rotation, and obstacle proximity along the path, 
respectively, and $w_t$, $w_r$, and $w_c$ are their corresponding weights. 
The translation and rotation costs penalize unnecessary load motions, 
while the obstacle proximity cost encourages paths with greater 
clearance from surrounding obstacles. With $w_t$ set to $1.0$ as a 
reference, $w_r$ and $w_c$ were empirically tuned to $0.5$ and $0.05$, 
respectively, to discourage unnecessary rotations and ensure that the 
proximity term dominated only near obstacles. The resulting path is 
post-processed and subsequently resampled to limit the translational 
and angular displacements between consecutive configurations while 
maintaining the defined spatial constraints. The final load path, as 
illustrated in Figure ~\ref{fig_2}, specifies the desired load position and 
orientation at each point along the path, which serve as references 
for crane motion and mobile robot control.

\subsection{Feedback loop and robot control during the moving phase}

\begin{figure*}[!b]
\centering
\includegraphics[width=1.0\textwidth]{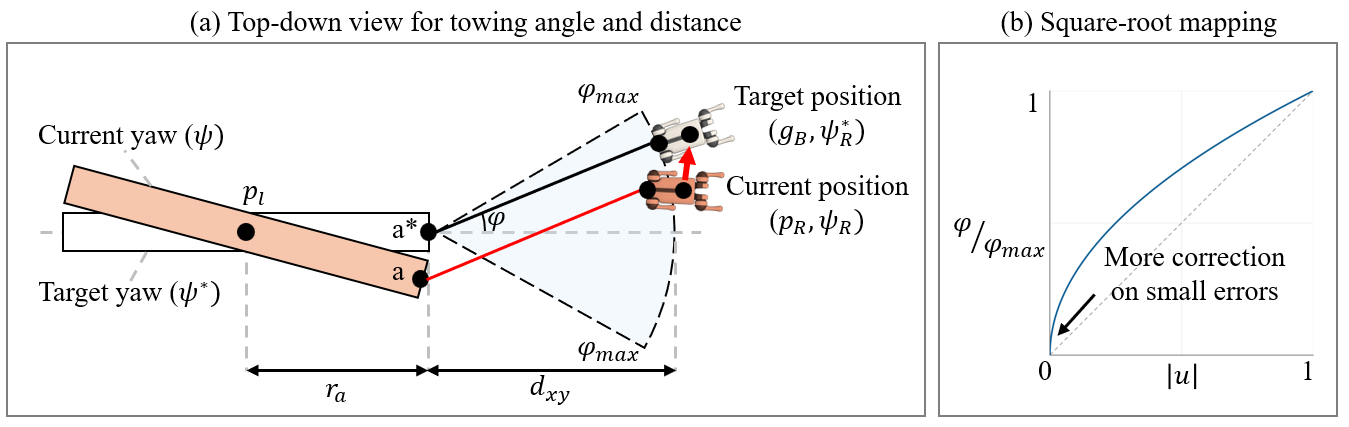}
\caption{Towing position determination and moment-based towing angle mapping}
\label{fig_4}
\end{figure*}

During the moving phase, the controller's objective is to control the 
mobile robot attached to the tagline so that the crane-suspended load 
tracks the target yaw along the planned path. Based on the current load 
position, the target yaw ($\psi^*$) is determined from the planned path, 
and the controller moves the mobile robot to adjust the load's 
orientation. Proportional-derivative (PD) feedback control is employed 
to track the target yaw and damp rotational oscillations of the load 
\cite{ref_28}. In designing the PD controller for load guiding, 
particular attention is given to the following control characteristics. 
First, since the tagline can only transmit tensile forces, the mobile 
robot must move to the opposite side of the load to generate a 
rotational moment in the opposite direction. The control delay 
associated with this repositioning must therefore be minimized. 
Second, mobile robots are often controlled through velocity commands 
rather than forces or moments. Therefore, the desired rotational moment 
on the load should be translated into velocity commands based on the 
relative geometry between the robot and the load.

Considering these characteristics, we established a dual-loop feedback 
controller, as conceptually illustrated in Figure ~\ref{fig_3}. The outer loop, 
indicated by black arrows, computes the desired rotational load 
moment ($\tau_d$) and the mobile robot's target towing position ($g$) 
based on feedback on the load's yaw angle ($\psi$) and angular 
velocity ($\omega$). The inner loop uses feedback on the mobile 
robot's state (i.e., robot's position $p_R$, yaw $\psi_R$, velocity 
$v_R$, and yaw rate $\dot{\psi}_R$) to generate linear and angular 
velocity commands ($v_{\mathrm{cmd}}$, $\omega_{R,\mathrm{cmd}}$). 
The velocity of the tagline attachment point on the load ($v_a$), 
computed from the load's position ($p_l$) and yaw angle ($\psi$), 
is also used as a feedforward term in this inner loop. The supervisory 
loop, indicated by orange arrows, monitors the load's yaw error to 
determine when to stop or resume crane movement. This feedback 
controller is organized into three core components (shown in blue in 
Figure ~\ref{fig_3}) for computing the desired moment, determining the target 
towing position, and tracking that position, along with a safety 
component (shown in orange in Figure ~\ref{fig_3}) for crane interlocking.

\subsubsection{Load moment calculation}

As the first step in the outer feedback loop, the controller computes 
the desired rotational moment applied to the load via linear feedback 
on the yaw error and yaw angular velocity (Eq.~\ref{eq:desired_moment}). 
Here, $\tau_d$ denotes the desired rotational moment, which is used 
in the inner loop to compute the velocity commands for the mobile robot. 
The proportional gain $K_p$, together with the yaw error $e$, drives 
the robot in a direction that reduces the error, while the damping 
gain $K_d$, together with the yaw rate $\omega$, serves to suppress 
rotational oscillations. $\psi^*$ is the target load yaw and $\psi$ 
is the current load yaw (Eq.~\ref{eq:desired_moment}). Based on 
preliminary testing in Isaac Sim, $K_p$ and $K_d$ were set to 
$200\,\mathrm{N\cdot m/rad}$ and $300\,\mathrm{N\cdot m\cdot s/rad}$, 
to achieve responsive yaw correction while limiting overshoot and 
oscillations.

\begin{equation}
\label{eq:desired_moment}
\tau_d = K_p e - K_d \omega, \qquad
e = \operatorname{wrap}(\psi^* - \psi)
\end{equation}

\subsubsection{Target anchor position calculation}

The target towing direction of the mobile robot is determined based on 
rotational moment $\tau_d$, computed in the outer loop. The robot cannot 
directly measure the tagline tension. Therefore, tension is managed 
indirectly by keeping the tagline taut, while the towing direction and 
distance are the primary manipulated variables for load control. 
Figure ~\ref{fig_4} illustrates the process of determining the towing position.

The towing position is designed with the following two considerations 
in mind. First, defining the target towing position relative to the 
current yaw causes the towing target point to rotate with the load, 
forcing the robot to follow the load's deviation and thereby delaying 
yaw error correction. In contrast, as illustrated in Figure ~\ref{fig_4}(a), 
referencing the target yaw aligns the robot's nominal position with 
the target axis, allowing the tagline to generate a restoring moment 
when the load deviates from the target yaw. Second, the towing region 
is restricted to a narrower sector rather than a semicircle to reduce 
the delay in reversing the rotational moment direction under 
tension-only control. Considering the lateral movement speed of the 
mobile robot, we set the maximum towing angle $\varphi_{\max}$ within 
this sector to $30^\circ$.

The instantaneous towing angle to be tracked within the towing sector 
is calculated as follows. First, the normalized moment $u$, defined 
as the ratio of the desired moment to the maximum moment that the 
tagline can generate, is calculated (Eq.~\ref{eq:normalized_moment}). 
The maximum moment is calculated using the maximum tension $T_{\max}$, 
the distance $r_a$ from the load's center of mass to the tagline 
attachment point, and the maximum towing angle $\varphi_{\max}$. 
$T_{\max}$ was set to $40\,\mathrm{N}$ based on the quadruped robot's 
reported capacity to withstand external forces in a previous 
study~\cite{ref_44}. This value can be set higher depending on the 
mobile robot's ability to withstand external forces.

\begin{equation}
\label{eq:normalized_moment}
\tau_{\max} = T_{\max} r_a \sin\varphi_{\max}, \qquad
u = \operatorname{sat}_{[-1,1]}\left(\frac{\tau_d}{\tau_{\max}}\right)
\end{equation}

As illustrated in Figure ~\ref{fig_4}(b), the towing angle $\varphi_d$ is determined 
using a square-root mapping of the normalized moment $u$ to prevent 
excessively weak corrective action for small errors that would 
otherwise result from a linear mapping 
(Eq.~\ref{eq:towing_angle}). 

\begin{equation}
\label{eq:towing_angle}
\varphi_d = \operatorname{sign}(u)\,\varphi_{\max}\sqrt{|u|}
\end{equation}

Before proceeding to robot control, the towing angle is updated 
subject to a maximum rate-of-change constraint 
(Eq.~\ref{eq:towing_angle_update}), while maintaining the maximum 
towing angle limit. To prevent excessively fast rotation commands, 
the maximum rate of change ($\dot{\varphi}_{\max}$) was set to 
$4^\circ/\mathrm{s}$. $\varphi_k$ is the actual towing angle applied 
at control step $k$.

\begin{equation}
\label{eq:towing_angle_update}
\begin{aligned}
\varphi_k = \operatorname{clip}\Big(
&\varphi_{k-1} + \operatorname{clip}\big(
\varphi_d-\varphi_{k-1}, 
-\dot{\varphi}_{\max}\Delta t, 
\dot{\varphi}_{\max}\Delta t
\big),\\
&-\varphi_{\max}, \varphi_{\max}
\Big)
\end{aligned}
\end{equation}

Once the towing direction is determined, the towing distance is 
calculated based on the tagline length. Let $L_c$ denote the tagline 
length used for control, $d$ the target distance between the tagline 
attachment points on the robot and the load, and $d_{xy}$ its projection 
onto the horizontal plane. First, $d$ is calculated based on the 
required tension $T_d$, accounting for the stiffness $\kappa$ of the 
tagline (Eq.~\ref{eq:towing_distance}). $\theta$ is the angle 
between the tagline and the longitudinal axis of the load. For an 
inextensible tagline, $L_c$ is used directly as $d$. Based on the 
calculated $d$, $d_{xy}$ is determined 
(Eq.~\ref{eq:horizontal_distance}). Here, the height difference 
$\Delta h$ is the difference between the heights of the tagline 
attachment points on the robot $h_r$ and the load $h_l$.

\begin{equation}
\label{eq:towing_distance}
T_d = \min\left(\frac{|\tau_d|}{r_a \sin\theta}, T_{\max}\right),
\qquad
d = L_c + \frac{T_d}{\kappa}
\end{equation}

\begin{equation}
\label{eq:horizontal_distance}
d_{xy} = \sqrt{d^2 - \Delta h^2},
\qquad
\Delta h = h_r - h_l
\end{equation}

Finally, the target towing position of the robot is determined using 
the target towing angle $\varphi_k$ and target towing distance $d_{xy}$, 
as expressed in Eq.~\ref{eq:target_towing_position}. Here, $g$ denotes 
the position vector of the tagline attachment point on the robot, and 
$g_B$ denotes the position vector of the robot's localization reference 
point. $a$ is the tagline attachment point on the load at the current 
yaw $\psi$, and $a^*$ is its position at the target yaw $\psi^*$. 
$\psi_R$ is the robot body's yaw, $n(\cdot)$ is the unit direction 
vector, and $R(\cdot)$ is the rotation matrix.

\begin{equation}
\label{eq:target_towing_position}
g = a^* + d_{xy}\,n(\varphi_k),
\qquad
g_B = g - R(\psi_R)\,b
\end{equation}

\subsubsection{Mobile robot’s velocity command calculation}

The inner loop generates velocity commands for the robot to move toward 
the calculated target towing position. Since the load is moving, the 
target towing position is continuously updated. The inner loop uses 
the velocity of the tagline attachment point on the load as a 
feedforward term, combined with a proportional term based on the 
position error and a damping term based on the relative velocity 
(Eq.~\ref{eq:linear_velocity_command}). $v_{\mathrm{cmd}}$ is the 
commanded robot velocity, $v_a$ the velocity of the load attachment 
point, $p_R$ the mobile robot's current position, $v_{\mathrm{att}}$ 
the velocity of the tagline attachment point on the robot, and 
$k_{\mathrm{ff}}$, $K_X$, and $K_V$ the feedforward, position, and 
damping gains.

\begin{equation}
\label{eq:linear_velocity_command}
v_{\mathrm{cmd}} = k_{\mathrm{ff}} v_a 
+ K_X (g_B - p_R) - K_V (v_{\mathrm{att}} - v_a)
\end{equation}

Additionally, the robot yaw is controlled through feedback to keep 
the robot facing the tagline attachment point on the load 
(Eq.~\ref{eq:angular_velocity_command}). This is because the 
quadruped robot exhibits greater resistance to external forces in the 
longitudinal direction than in the lateral direction~\cite{ref_44}. 
The resulting velocity commands are adjusted to accommodate the 
robot's locomotion limits, with a lower bound that overcomes its 
velocity dead zone and an upper bound on the forward and lateral speeds.

\begin{equation}
\label{eq:angular_velocity_command}
\begin{aligned}
\omega_{R,\mathrm{cmd}} &= \operatorname{sat}\Big(
K_{\psi}\operatorname{wrap}(\psi_R^* - \psi_R) 
- K_{\psi d}\dot{\psi}_R \Big),\\
\psi_R^* &= \operatorname{atan2}(a - p_{\mathrm{att}})
\end{aligned}
\end{equation}

Based on preliminary testing in Isaac Sim, $k_{\mathrm{ff}}$, $K_X$, 
$K_V$, $K_{\psi}$, and $K_{\psi d}$ were set to $1.0$, 
$1.6\,\mathrm{s}^{-1}$, $0.25$, $1.7\,\mathrm{s}^{-1}$, and $0.10$, 
respectively. Although these gain values were not systematically 
optimized in this study, they were selected to achieve comparable 
position and yaw response rates 
($K_X = 1.6\,\mathrm{s}^{-1}$, $K_{\psi} = 1.7\,\mathrm{s}^{-1}$), 
while $K_V$ and $K_{\psi d}$ were adjusted to regulate velocity 
feedback.

\subsubsection{Yaw error-based crane interlock}

An additional safety mechanism is implemented during the moving phase. 
If the absolute load yaw error exceeds $e_{\mathrm{stop}}$, the crane 
stops its translational motion and waits for the mobile robot to realign 
the load. Once the absolute yaw error falls below $e_{\mathrm{start}}$ 
and the absolute yaw rate remains below or equal to 
$\omega_{\mathrm{start}}$, a start command is issued and the crane 
resumes its translational motion. In our testing, $e_{\mathrm{stop}}$, 
$e_{\mathrm{start}}$, and $\omega_{\mathrm{start}}$ are set to 
$20^\circ$, $7.5^\circ$, and $4^\circ/\mathrm{s}$, respectively. 
This mechanism prevents the load from continuing its translational 
motion while its yaw deviates significantly from the target orientation.

\subsubsection{Tagline length calibration and length margin}

The tagline length is an important parameter of the proposed controller. 
If the tagline length used by the controller is shorter than its actual 
length, the tagline may become slack, delaying the application of 
control forces to the load and potentially leading to additional 
oscillations. During physical robot testing, the position of the knot 
may shift slightly as the tagline is tied and pulled, resulting in 
variations in its effective length. Therefore, prior to lifting, a 
tagline length calibration is autonomously performed in which the 
mobile robot pulls the tagline to estimate its effective length 
($L_{\mathrm{est}}$). The mobile robot moves away from the load 
resting on the ground until it can no longer move farther. At this 
point, the tagline length is estimated using the Pythagorean theorem 
based on the robot's position and the initial position of the load.

In addition, a tagline length margin $\eta$ is introduced to set 
the controller's tagline length $L_c$ to a value greater than the 
estimated actual length $L_{\mathrm{est}}$. In other words, the 
robot attempts to pull the tagline from a position slightly farther 
from the load than would otherwise be required. This margin ensures 
that the tagline remains taut even in the presence of robot 
localization errors or load position estimation errors during motion. 
In addition, this margin provides tolerance to uncertainties in 
geometric input parameters, allowing the controller to operate even 
when parameters such as the load dimensions are specified approximately. 
This makes the controller well suited to construction environments, 
where precise measurements of all input parameters for every operation 
are often impractical. Based on preliminary tests, the tagline length 
margin $\eta$ was set to $15\%$ to maintain effective tagline tension 
despite errors arising during motions.

\subsection{Feedback loop and robot control during the lowering phase}

During the final lowering phase, more precise yaw adjustments are 
required as the crane lowers the load into its final position. To 
achieve this, a pull-and-wait strategy is employed. The feedback 
control strategy used in the moving phase is retained, with the 
following modifications. The velocity command of the inner loop is 
decomposed into two components along the unit vector of the tagline 
direction $\hat{u}$ and its perpendicular unit vector $\hat{t}$, 
with each component governed by a different control rule. The radial 
velocity command $v_r$ is maintained at or above a minimum outward 
relative velocity $v_{\mathrm{hold}}$ ($0.05\,\mathrm{m/s}$) to 
continuously maintain pretension in the tagline 
(Eq.~\ref{eq:radial_tangential_velocity}). The tangential component 
$v_t$, which induces load rotation, is applied intermittently 
according to a pulse function $P(t)$ 
(Eq.~\ref{eq:radial_tangential_velocity}).

\begin{equation}
\label{eq:radial_tangential_velocity}
\begin{aligned}
v_r &= \max\left(v_{\mathrm{hold}}, 
(v_{\mathrm{cmd}} - v_a) \cdot \hat{u}\right),\\
v_t &= P(t) \cdot (v_{\mathrm{cmd}} - v_a) \cdot \hat{t}
\end{aligned}
\end{equation}

In our tests, each cycle consists of a correction period of $t_c$ 
followed by a waiting period of $t_w$. This strategy allows the load 
to stabilize between corrections while enabling more precise yaw 
adjustments as the load is lowered. In Isaac Sim, $t_c$ and $t_w$ 
were set to $1.5\,\mathrm{s}$ and $2\,\mathrm{s}$, respectively. 
In the physical robot setup, they were set to $1\,\mathrm{s}$ and 
$4\,\mathrm{s}$, respectively, to allow additional stabilization 
time given the robot's shorter gait cycle. As in the moving phase, 
the resulting command is shaped to the robot's locomotion limits, 
with a lower bound that overcomes its velocity dead zone and upper 
bounds on its forward and lateral speeds. $\gamma(t)$ is 1 while 
a correction pulse is active ($P(t) \neq 0$) and 0 in the hold 
state, so the feedforward term is omitted during hold. The resulting 
$v_{\mathrm{cmd,final}}$ is given by 
Eq.~\ref{eq:final_velocity_command}.

\begin{equation}
\label{eq:final_velocity_command}
v_{\mathrm{cmd,final}} = \gamma(t)\,v_a 
+ v_r\,\hat{u} + v_t\,\hat{t}
\end{equation}

To achieve greater placement accuracy during lowering, two control 
parameters used in the moving phase are progressively adjusted: 
the yaw error threshold and the tagline length margin. Unlike the 
moving phase, where the yaw error threshold is fixed at $20^\circ$, 
the lowering phase is divided into four stages based on the load 
height, with progressively tighter interlock thresholds. The 
thresholds were set to $7^\circ$, $5^\circ$, $3^\circ$, and 
$0.5^\circ$ in Isaac Sim and $7^\circ$, $5^\circ$, $3^\circ$, 
and $3^\circ$ during physical robot testing. The final threshold 
during physical robot testing was set to $3^\circ$ because 
vibrations caused by the robot's footsteps resulted in excessively 
long lowering times at lower thresholds. The implications of this 
limitation are further discussed in the Discussion section. In 
addition, the tagline length margin $\eta$ is progressively reduced 
from $15\%$ to $3\%$, as larger margins can lead to excessive 
pulling forces that displace the load toward the mobile robot 
and increase positional errors at final placement.

\section{Implementation}
\label{sec:Implementation}

\begin{figure*}[!t]
\centering
\includegraphics[width=1.0\textwidth]{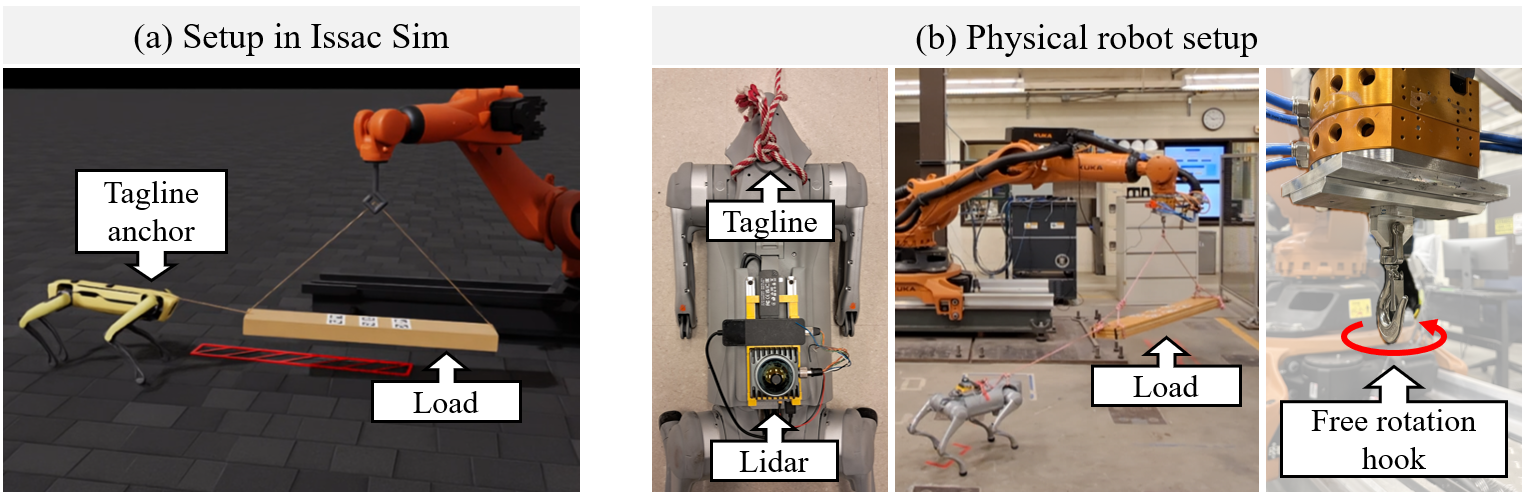}
\caption{Isaac Sim and physical robot testing setup}
\label{fig_5}
\end{figure*}

We implemented the proposed planning and control framework in both Nvidia Isaac Sim and a physical robot setup. Each setup consisted of a quadruped robot and an industrial robotic arm that emulates an automated crane. We first used Isaac Sim to assess the feasibility of the framework before conducting physical robot testing. By emulating crane operations using an industrial robotic arm, we aimed to test the proposed framework in a smaller-scale, controlled environment prior to its application to full-scale crane operations. To emulate crane motion, additional constraints were imposed on the degrees of freedom of the robotic arm. During the lifting and lowering phases, the end effector was constrained to move only vertically, without tilting, whereas during the transportation phase, it was restricted to horizontal translation, while maintaining a constant height. Furthermore, to emulate the characteristics of a conventional crane, the orientation of the end effector was fixed, and a freely rotating swivel hook was attached to allow the suspended load to rotate independently of the end effector.

\subsection{Robot setup in Isaac Sim and physical robot testing}

The proposed framework is implemented in Isaac Sim using models of the KUKA KR 120 R2500 Pro with a KL 100-2 linear rail and the quadruped robot Boston Dynamics Spot to test suspended-load guiding through physics-based simulation. Figure ~\ref{fig_5}(a) shows the Isaac Sim setup. In Isaac Sim, an OpenUSD distance joint with its maximum distance set to the tagline length models tension when taut and exerts no force when slack \cite{ref_46}. As localization is not a focus of this study, ground-truth robot positions were used in Isaac Sim without simulated LiDAR. The proposed framework and Isaac Sim were run on a single desktop computer equipped with an Intel Core i7 CPU, an NVIDIA RTX 4070 GPU, and 32 GB of RAM.

The physical robot testing setup consists of a KUKA KR 120 R2700 extra HA industrial robotic arm mounted on a KL 4000 linear rail and a Unitree Go2 quadruped robot. Figure ~\ref{fig_5}(b) shows the setup. The Unitree Go2 is equipped with a Livox mid-360s LiDAR sensor and performs real-time localization based on 2D Simultaneous Localization and Mapping (SLAM). The control system is distributed across two computers that exchange information in real time. These include the desktop computer used in the Isaac implementation and the Jetson Orin Nano onboard the Unitree Go2.

\subsection{Software architecture and communication of the implemented framework }

\begin{figure*}[!t]
\centering
\includegraphics[width=0.9\textwidth]{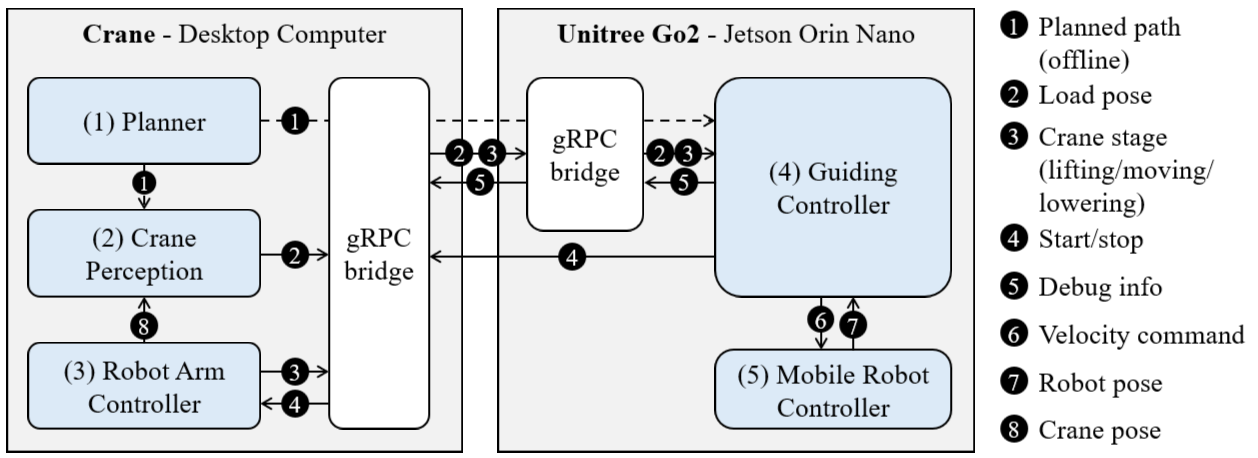}
\caption{Software architecture and communication flow of the physical robot implementation}
\label{fig_6}
\end{figure*}

Since the software architectures of Isaac Sim and physical robot implementations are largely similar, we describe the software architecture based on the physical robot implementation. The software architecture consists of five core modules, as illustrated in Figure ~\ref{fig_6}. The first module is the Planner, which incorporates the proposed planning method. The second module is Crane Perception, which estimates the load's pose (position and orientation) from camera images and provides this information to the Guiding Controller. The operation of the perception module is further described in Section 4.3. The third module is the Robot Arm Controller, which generates Cartesian trajectories using MoveIt and controls the robotic arm through the KUKA Robot Sensor Interface (RSI) \cite{ref_47}. The fourth module is the Guiding Controller, which incorporates the proposed dual-loop feedback algorithm. The fifth module is the Mobile Robot Controller, which interfaces with the robot hardware through the Unitree Software Development Kit (SDK), provides localization information, and relays motion commands to the robot. 

\begin{figure*}[!b]
\centering
\includegraphics[width=1.0\textwidth]{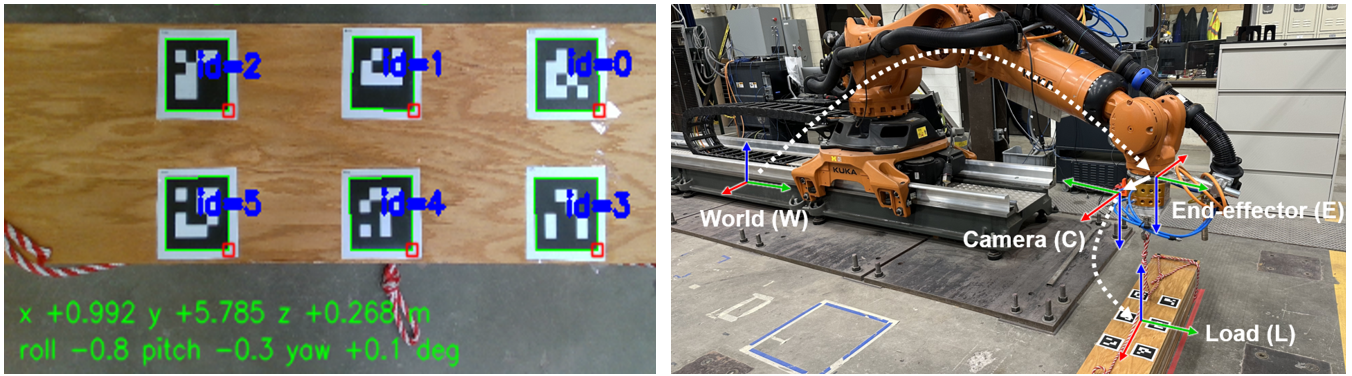}
\caption{Camera-based load state estimation: ArUco marker detection and pose estimation (left) and coordinate transformations for obtaining the load pose in the world coordinate frame (right)}
\label{fig_7}
\end{figure*}

In the physical robot setup, the crane-side modules and the Guiding Controller run on separate computers and exchange information at a frequency exceeding 20 Hz via gRPC Remote Procedure Calls \cite{ref_48}. The crane-side modules transmit the estimated load pose and the current operational phase (lifting, moving, or lowering) to the Guiding Controller. In return, the Guiding Controller sends crane start/stop commands, which are relayed to the Robot Arm Controller, along with the mobile robot’s pose for debugging and data recording. In Isaac Sim, all modules run on a single computer. Most of the software architecture remains unchanged, while the robot-specific modules (i.e., the Mobile Robot Controller and Robot Arm Controller) are adapted to interface with the simulated robots.

\begin{figure*}[!b]
\centering
\includegraphics[width=1.0\textwidth]{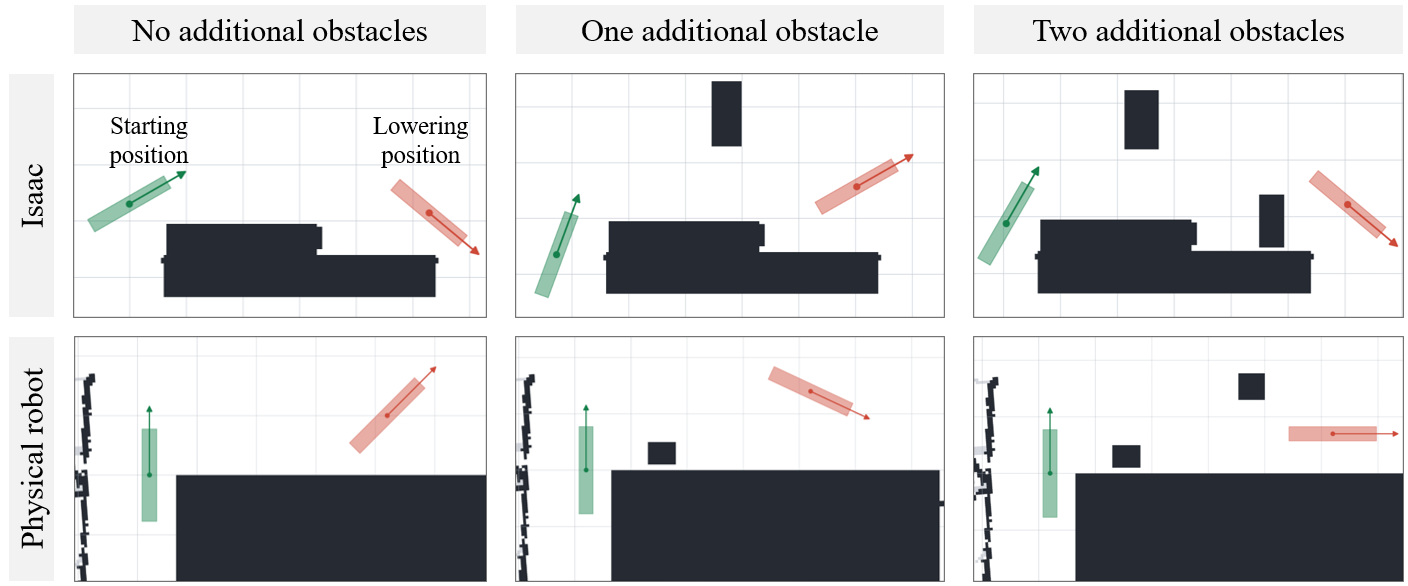}
\caption{Test scenario examples on Isaac and physical robot setup}
\label{fig_8}
\end{figure*}

\subsection{Perception and load pose estimation}

To enable feedback control in the proposed framework, the position and orientation of the suspended load must be continuously estimated during operation. To this end, a downward-facing camera was mounted on the end-effector of the robotic arm serving as the crane. This camera configuration is similar to hook-mounted camera systems already used in crane operations to monitor suspended loads. The intrinsic parameters provided by the Intel RealSense camera were used in the physical robot setup, while those defined in Isaac Sim were used in the simulation implementation. In the physical robot setup, the RGB camera of an Intel RealSense D435i was used, while a virtual RGB camera in Isaac Sim was used in the simulation implementation. The RealSense camera’s depth data were not used in this study.

The 3D pose of the suspended load was estimated using ArUco marker detection and the Perspective-n-Point (PnP) method \cite{ref_49}. As illustrated in Figure ~\ref{fig_7}(left), six ArUco markers were arranged in two rows of three on the top surface of the load. The 2D corner coordinates of the detected markers were matched with their predefined 3D coordinates in the load coordinate frame. Based on these 2D–3D correspondences and the camera intrinsic parameters, the six-degree-of-freedom (6-DoF) pose of the load was estimated in the camera coordinate frame. To improve the reliability of pose estimation, at least two detected markers were required.

Since the camera moves with the crane, the estimated load pose must be transformed into the world coordinate frame, as illustrated in Figure ~\ref{fig_7}(right). The camera-to-end-effector transformation was obtained through hand-eye calibration in the physical robot setup and predefined in Isaac Sim. The current end-effector pose in the world coordinate frame was obtained from the robotic arm. By combining these transformations with the estimated load pose in the camera frame, the 3D position (x, y, z) and orientation (roll, pitch, yaw) of the load in the world frame were obtained.

\section{Testing}
\label{sec:Testing}

We tested the proposed planning and control framework in both Isaac Sim and a physical robot setup. Specifically, the testing aimed to achieve three objectives. The first was to test the framework's ability to plan a load path and orientation while accounting for the load geometry, guiding zone, and obstacles. The second was to test the proposed controller's ability to accurately guide the load along the planned path while tracking the planned orientation using a mobile robot. The third objective was to assess the accuracy of final load placement in terms of both position and orientation. Although Isaac Sim was used to assess feasibility before physical robot testing, the conditions could not be matched perfectly between the two setups. Therefore, by comparing the results, we sought to examine how differences in these conditions may have influenced the observed performance.

\subsection{Testing scenarios}

We designed a set of test scenarios comprising various combinations of starting positions, target positions, obstacle configurations, and loads to be transported. Here, the starting and target positions encompass both the position and orientation of the load. In both Isaac Sim and the physical robot setup, we tested 12 scenarios, generated by combining six configurations with two loads of different masses. Each scenario was tested twice, resulting in 24 trials per environment and 48 trials in total.

In addition to the intentionally placed additional obstacles, the space occupied by the linear rail of the KUKA robot was also treated as an obstacle. Each obstacle configuration was designed to admit at least one feasible route, with a minimum clearance of 0.5 m between the load and surrounding obstacles and sufficient space for both the load and the mobile robot to pass while respecting the robot’s guiding-zone constraints. Furthermore, to effectively test the proposed framework’s load guiding capabilities, trivial obstacle configurations that allowed collision-free transportation without requiring load orientation adjustments were excluded. Figure ~\ref{fig_8} illustrates several representative test scenarios with different obstacle configurations. Of the 12 scenarios, four involved no additional obstacles, as shown in the leftmost images, requiring only the KUKA rail to be considered. In another four scenarios, one additional obstacle was placed, as shown in the middle images, and the load could collide with it if its orientation was not properly aligned. The remaining four scenarios involved two additional obstacles, as shown in the rightmost image, requiring path planning and load guiding through the gap while accounting for both obstacles.

\begin{figure*}[!t]
\centering
\includegraphics[width=0.85\textwidth]{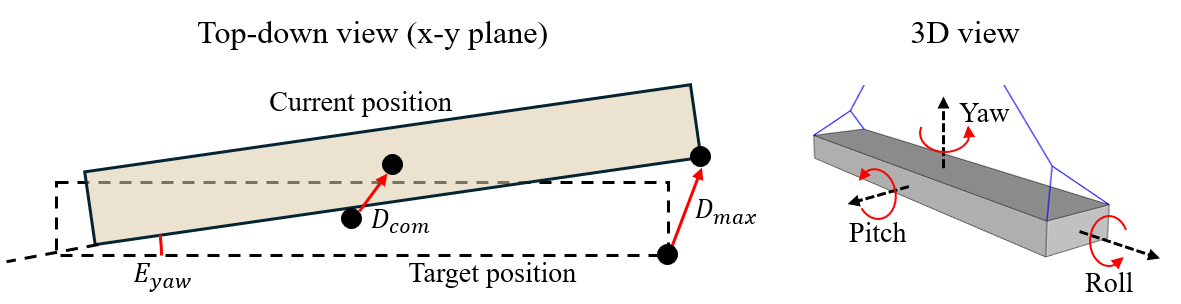}
\caption{A visual representation of the metric}
\label{fig_9}
\end{figure*}

Beam-shaped loads were selected for testing because they represent 
common structural components transported by cranes on construction 
sites. Their elongated geometry makes collision-free transportation 
and precise final placement particularly sensitive to load orientation, 
providing a suitable test case. Within the mass range that the KUKA 
robot could reliably lift, two loads of different masses were used 
in each environment: $40\,\mathrm{kg}$ and $80\,\mathrm{kg}$ in 
Isaac Sim, and $15\,\mathrm{kg}$ and $35\,\mathrm{kg}$ in the 
physical robot setup. All beams measured $152.6\,\mathrm{cm}$ along 
their longitudinal axis and $25.3\,\mathrm{cm}$ in width. The tagline 
was attached to the load approximately $5\,\mathrm{cm}$ inward from 
its edge. Accordingly, $r_a$ was set to $71.5\,\mathrm{cm}$ in the 
testing. For path planning, we set the safety margin to 
$20\,\mathrm{cm}$ considering the load dimensions, corresponding 
approximately to the displacement of a beam end under a yaw deviation 
of $15^\circ$.

\subsection{Performance metrics}

We measured the following performance metrics at each phase. First, 
we assessed whether a feasible load path, including load orientation, 
was successfully generated while accounting for the mobile robot's 
guiding zone. Planning success is a commonly used performance metric 
in robot motion planning research~\cite{ref_50}.

Second, during the moving phase, we measured the load's positional 
deviation from the planned path and yaw deviation from the planned 
orientation. Specifically, we measured three metrics illustrated in 
Figure ~\ref{fig_9}. We measured the load's yaw deviation $E_{\mathrm{yaw}}$ 
from the target yaw, the distance between the load's center of mass 
and the planned path $D_{\mathrm{com}}$, and the distance between 
the point on the load that deviates most and the planned path 
$D_{\max}$. All three values are absolute values. Here, the target 
pose is defined by the point on the planned path closest to the 
load's current position and the corresponding planned yaw. Each 
metric was evaluated at $10\,\mathrm{Hz}$ and averaged over all 
samples during the moving phase, yielding one trial-level average 
for each metric: $\overline{E_{\mathrm{yaw}}}$, 
$\overline{D_{\mathrm{com}}}$, and $\overline{D}_{\max}$. 
In addition, we recorded whether either the load or the mobile robot 
collided with any of the placed obstacles. Although roll, pitch, 
and $z$-position of the load are not directly controlled by the load 
guiding, minimizing their variations during crane operation is 
desirable for reducing oscillation. Accordingly, we report the 
average and standard deviation of roll 
($\overline{\mathrm{roll}}$, $s_{\mathrm{roll}}$), pitch 
($\overline{\mathrm{pitch}}$, $s_{\mathrm{pitch}}$), and 
$z$-position ($\bar{z}$, $s_z$) as supplementary metrics.

Third, during the lowering phase, we measured $E_{\mathrm{yaw}}$, 
$D_{\mathrm{com}}$, and $D_{\max}$ for the final load pose and the 
target load pose. For both the moving and lowering phases, the 
performance metrics were obtained by macro-averaging the 
corresponding trial-level values. In Isaac Sim, the load pose 
(position and orientation) was recorded using the ground-truth data 
available in the simulation. In the physical robot setup, the load 
pose was estimated from perception and recorded.

\subsection{Comparative testing}

To compare the contribution of the towing robot to the proposed framework, we conducted crane-only trials under the same 12 scenarios tested with a physical quadruped robot. These crane-only trials provided a baseline for characterizing load motion under the same scenarios and crane trajectories, but without active guidance from the mobile robot. This comparison illustrates the role of robot-based guidance in controlling the suspended load. We conducted one trial for each scenario. The obstacles were placed in the same locations as in the guiding trials, and the crane followed the same translational path.

\section{Results}
\label{sec:Results}

\begin{figure*}[!t]
\centering
\includegraphics[width=0.9\textwidth]{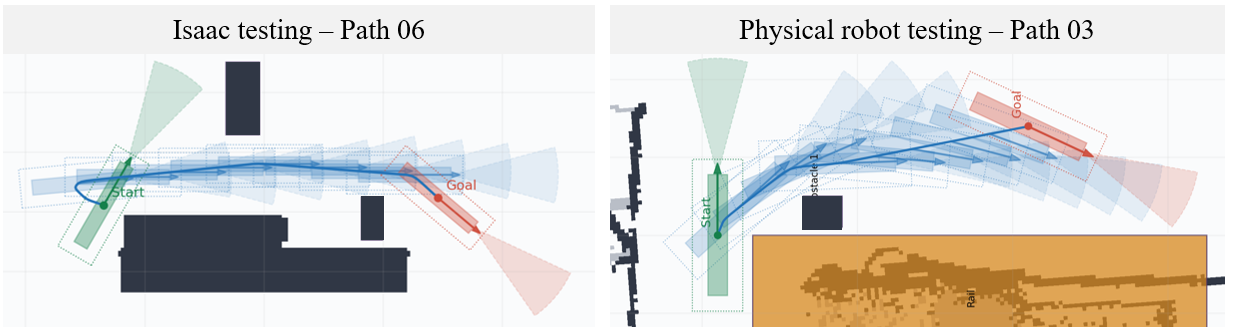}
\caption{Example results for the planning}
\label{fig_10}
\end{figure*}

\begin{table*}[t!]
\centering
\caption{Planning and control performance on simulation and physical robot testing.}
\label{tab:performance}
\resizebox{\textwidth}{!}{%
\begin{tabular}{cccccccc}
\toprule
Phase
 & \multicolumn{4}{c}{Moving}
 & \multicolumn{3}{c}{Lowering (Final Placement)} \\
\cmidrule(lr){2-5}
\cmidrule(lr){6-8}
Metric
 & \makecell{Collision\\rate (\%)}
 & \makecell{$\overline{E_{\mathrm{yaw}}}$\\(degree)}
 & \makecell{$\overline{D_{\mathrm{com}}}$\\(cm)}
 & \makecell{$\overline{D_{\mathrm{max}}}$\\(cm)}
 & \makecell{$E_{\mathrm{yaw}}$\\(degree)}
 & \makecell{$D_{\mathrm{com}}$\\(cm)}
 & \makecell{$D_{\mathrm{max}}$\\(cm)} \\
\midrule
\makecell{Simulation\\($n=24$)}
 & \makecell{0.0\\(0/24)}
 & $3.69 \pm 0.46$
 & $1.20 \pm 0.27$
 & $5.97 \pm 0.45$
 & $0.54 \pm 0.39$
 & $0.92 \pm 1.07$
 & $1.61 \pm 1.17$ \\
\addlinespace
\makecell{Physical robot\\($n=24$)}
 & \makecell{0.0\\(0/24)}
 & $2.08 \pm 0.45$
 & $1.55 \pm 0.64$
 & $4.16 \pm 0.78$
 & $1.10 \pm 0.73$
 & $2.84 \pm 0.90$
 & $3.81 \pm 1.10$ \\
\bottomrule
\end{tabular}%
}
\end{table*}

\begin{table*}[!b]
\centering
\caption{Supplementary metrics on moving phase.}
\label{tab:supplementary_metrics}
\begin{tabular*}{\textwidth}{@{\extracolsep{\fill}}ccccccc@{}}
\toprule
Phase & \multicolumn{6}{c}{Moving} \\
\cmidrule(lr){2-7}
Metric
 & \makecell{$\overline{\mathit{roll}}$\\(degree)}
 & \makecell{$s_{\mathit{roll}}$\\(degree)}
 & \makecell{$\overline{\mathit{pitch}}$\\(degree)}
 & \makecell{$s_{\mathit{pitch}}$\\(degree)}
 & \makecell{$\bar{z}$\\(cm)}
 & \makecell{$s_z$\\(cm)} \\
\midrule
\makecell{Simulation\\($n=24$)}
 & 0.01 & 0.80 & $-3.43$ & 1.35 & 44.58 & 0.24 \\
\addlinespace
\makecell{Physical robot\\($n=24$)}
 & $-1.29$ & 0.59 & $-3.01$ & 0.78 & 61.11 & 0.25 \\
\bottomrule
\end{tabular*}
\end{table*}

\subsection{Results on simulation and physical robot testing}

We conducted 24 trials in Isaac Sim and 24 trials in the physical robot setup. The supplementary video, available at \url{https://youtu.be/iWiHoA9PtWM}, illustrates an example of a physical robot test in which a quadruped robot guides a suspended load during transport and placement. First, for the planning stage, we generated a path for each obstacle configuration, accounting for both obstacle locations and the load-guiding range. Several examples are shown in Figure ~\ref{fig_10}. As illustrated in the figure, planning accounted for both the path and the load yaw along it. In particular, the left image in Figure ~\ref{fig_10} shows the load initially moving in the opposite direction to create sufficient clearance before turning back toward the target. 

The metrics evaluated during the moving and lowering phases are 
reported in Table~\ref{tab:performance}. The reported values of $E_{\mathrm{yaw}}$, 
$D_{\mathrm{com}}$, and $D_{\max}$ are macro-averages across trials. 
The value following $\pm$ represents the standard deviation across 
the macro-averaged results.

During the moving phase, the average yaw deviation $\overline{E_{\mathrm{yaw}}}$ was $3.69^\circ$ in Isaac and $2.08^\circ$ in the physical robot testing. In both settings, the average error remained below $4^\circ$. Moreover, the average x-y position error at the point on the load with the greatest deviation $\overline{D_{\mathrm{max}}}$ was 5.97 cm in Isaac and 4.16 cm in the physical robot testing. In actual construction settings, load trajectories are generally planned with clearances of tens of centimeters to several meters from surrounding structures and obstacles \cite{ref_51, ref_52, ref_53}. Therefore, an average maximum deviation ($\overline{D_{\mathrm{max}}}$) of less than 10 cm can be considered sufficiently accurate for load guidance. Additionally, no obstacle collisions occurred during testing.

\begin{figure*}[!t]
\centering
\includegraphics[width=1.0\textwidth]{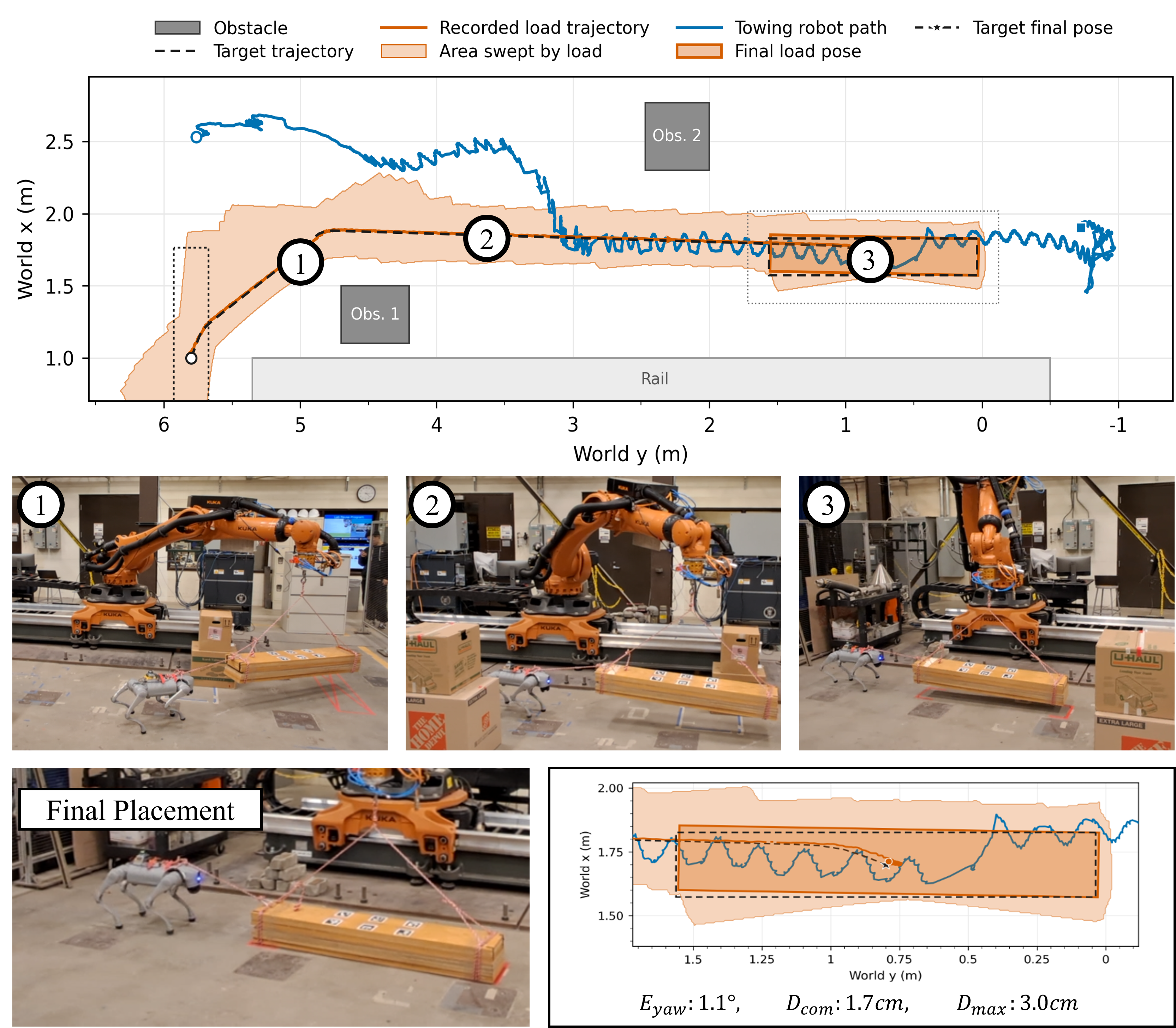}
\caption{Example load guiding results on moving and final placement phase}
\label{fig_11}
\end{figure*}

At the final placement, the average deviation of the center of mass $D_{\mathrm{com}}$ was 0.92 cm in simulation and 2.84 cm in the physical robot testing, while the yaw deviation $E_{\mathrm{yaw}}$ was $0.54^\circ$ and $1.10^\circ$, respectively. In addition, the average maximum deviation ($D_{\mathrm{max}}$) was 1.61 cm in Isaac and 3.81 cm in physical robot testing. Figure ~\ref{fig_11} shows the robot guiding the load during the moving and final positioning phases. In panel 1 in Figure ~\ref{fig_11}, the robot guides the load around a corner to avoid an obstacle. In panel 2, the robot guides the load between two obstacles. Finally, panel 3 shows the load reaching its target location. The placement image below shows that the load was lowered close to its target location. Even so, an orientation error of $1.1^\circ$ resulted in a maximum deviation ($D_{\mathrm{max}}$) of approximately 3 cm.

In addition to yaw and position metrics, Table ~\ref{tab:supplementary_metrics} reports supplementary statistics for the load's roll, pitch, and vertical position during the moving phase. Although these variables are not directly controlled by the mobile robot during guiding, minimizing their deviations is desirable for stable load transportation. For roll, the standard deviation was below $1^\circ$, and the load remained nearly level with the ground. The load exhibited a pitch inclination of approximately $-3^\circ$ as the robot pulled in one direction at the end of the load. However, the oscillation was limited, with the pitch standard deviation remaining around $1^\circ$. The $z$-position was held at a fixed setpoint, and its standard deviation also remained below 0.3 cm.

\subsection{Comparative test results}

The results of crane-only trials conducted across the same 12 scenarios in the physical setup are presented in Table ~\ref{tab:guiding_comparison}. The results showed small position errors of 0.89 cm during the moving phase and 1.22 cm at final placement. However, without guiding, the average yaw deviation $\overline{E_{\mathrm{yaw}}}$ during the moving phase and the final yaw deviation $E_{\mathrm{yaw}}$ were $61.18^\circ$ and $83.86^\circ$, respectively, compared with $2.08^\circ$ and $1.10^\circ$ with the towing robot. Such errors also resulted in a large maximum deviation $D_{\mathrm{max}}$ of 94.23 cm at final placement. In addition, no collisions occurred in all 24 trials when load guiding was used. However, without guiding, collisions occurred in 7 of the 8 trials that included at least one placed obstacle, out of 12 trials total.

\begin{table*}[!t]
\centering
\caption{Performance comparison with and without robotic load guiding.}
\label{tab:guiding_comparison}
\begin{tabular*}{\textwidth}{@{\extracolsep{\fill}}cccccccc@{}}
\toprule
Phase & \multicolumn{4}{c}{Moving}
      & \multicolumn{3}{c}{Lowering (Final Placement)} \\
\cmidrule(lr){2-5}
\cmidrule(lr){6-8}
Metric
 & \makecell{Collision\\rate (\%)}
 & \makecell{$\overline{E_{\mathrm{yaw}}}$\\(degree)}
 & \makecell{$\overline{D_{\mathrm{com}}}$\\(cm)}
 & \makecell{$\overline{D_{\mathrm{max}}}$\\(cm)}
 & \makecell{$E_{\mathrm{yaw}}$\\(degree)}
 & \makecell{$D_{\mathrm{com}}$\\(cm)}
 & \makecell{$D_{\mathrm{max}}$\\(cm)} \\
\midrule
\makecell{With guiding\\($n=24$)}
 & \makecell{0.0\\(0/24)}
 & 2.08 & 1.55 & 4.16 & 1.10 & 2.84 & 3.81 \\
\addlinespace
\makecell{Without guiding\\($n=12$)}
 & \makecell{58.3\\(7/12)}
 & 61.18 & 0.89 & 73.82 & 83.86 & 1.22 & 94.23 \\
\bottomrule
\end{tabular*}
\end{table*}

\begin{figure*}[b!]
\centering
\includegraphics[width=1.0\textwidth]{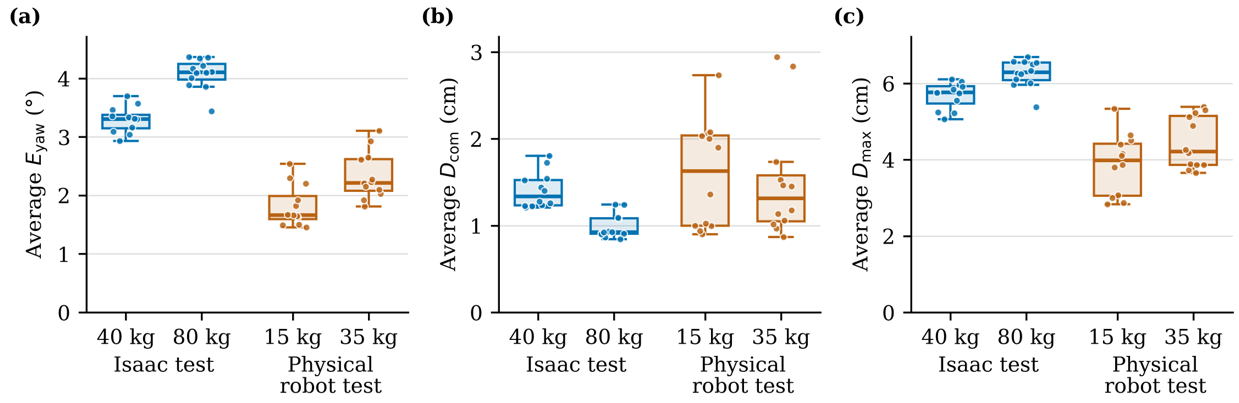}
\caption{Distribution of errors during the moving phase}
\label{fig_12}
\end{figure*}

\section{Discussions}
\label{sec:Discussions}

The planning and control framework proposed in this study aims to autonomously guide crane-suspended loads using a general-purpose mobile robot. Specifically, the framework encompasses the entire process: planning the load’s path, guiding it during motion, and accurately positioning it at the target location. First, the planning stage generated a path for the robot to follow while guiding the load and specified the desired load orientation at each point, thereby enabling the subsequent moving and lowering phases. Paths were generated for 24 scenarios across the simulation and physical robot testing. Manual verification confirmed that, if followed accurately, each path would allow the load to reach its target without colliding with obstacles. This work did not focus on planning efficiency. However, future studies could investigate how efficiently routes can be generated and how much the time required for robot-assisted load guiding can be reduced.

During the moving phase, the proposed framework achieved average yaw errors of $3.69^\circ$ in simulation and $2.08^\circ$ during physical robot testing, both below $4^\circ$. The displacement at the point of maximum error was limited to 5.97 cm and 4.16 cm, respectively. Notably, this average error remained below 5 cm in the physical robot trials. Because there is currently almost no research on autonomous load guiding with mobile robots, direct quantitative comparisons with prior work are difficult. Studies on autonomous crane operation have reported errors of 10--30 cm based solely on the load's center of mass \cite{ref_8,ref_54}. The error remained relatively small compared with this range even when calculated using the load's maximum deviation during motion, rather than only its center-of-mass deviation. In practice, guidelines recommend maintaining approximately 60 cm of clearance from surrounding structures \cite{ref_52} and at least 3 m from hazards such as power lines \cite{ref_53}. These recommendations suggest that crane loads are generally moved with clearances on the order of tens of centimeters or more. Therefore, the observed deviation $\overline{D_{\mathrm{max}}}$ of 4.16 cm can be considered sufficiently small for moving the short beam (1.53 m) used in this study. Under the current testing conditions, longer structural components, which can reach several tens of meters in length on construction sites, were not tested. Longer loads exhibit greater positional deviations at their extremities for a given yaw error, but they may also reduce the sensitivity of yaw deviations to robot positioning and guiding errors. Given these competing effects, future research should conduct testing and comparative analyses with longer structural components used on actual construction sites.

We examined the errors during the moving phase in greater detail. Figure ~\ref{fig_12} shows the center-of-mass and yaw errors observed in the Isaac Sim and physical robot testing. First, yaw errors during the moving phase were greater in simulation than in the physical robot testing. This difference appears to be attributed to the crane's movement speed. The velocity profiles were automatically generated during crane motion planning and differed between the two environments, resulting in average load speeds of 4.9 cm/s in simulation and 2.3 cm/s in physical robot testing. The lower crane speed in the physical robot testing may therefore have provided more time to correct deviations, contributing to the smaller observed errors. Second, yaw errors were smaller for lighter loads, while translational errors were smaller for heavier loads. This trend may be attributed to the load's inertia. A higher moment of inertia makes it more difficult for the mobile robot to change the load's orientation through applied moments, resulting in larger yaw errors. In contrast, since the mobile robot does not directly control the load's translational motion, heavier loads' centers of mass were less affected by towing forces and followed the planned translational path more closely.

\begin{figure*}[!t]
\centering
\includegraphics[width=1.0\textwidth]{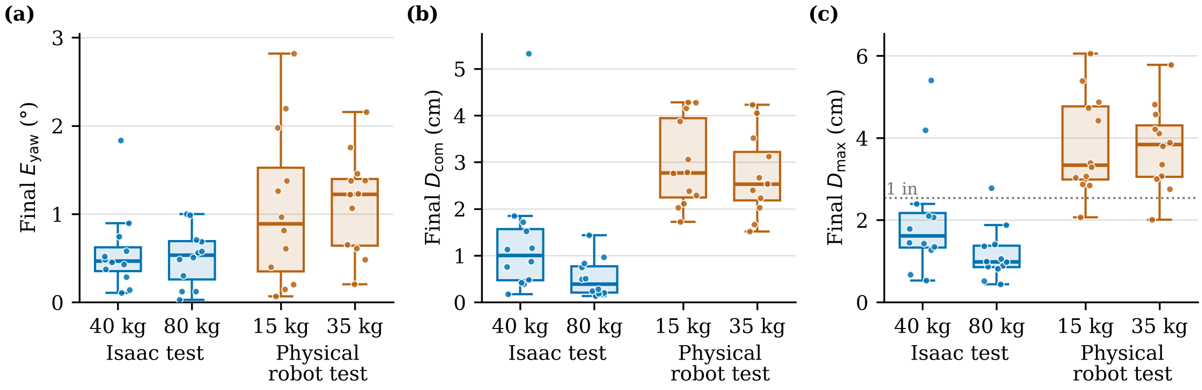}
\caption{Distribution of errors at final placement}
\label{fig_13}
\end{figure*}

Both roll and pitch remained relatively stable in the Isaac Sim and physical robot testing, with standard deviations around $1^\circ$. Overall, the results indicate that the guiding process did not introduce significant instability in the load's orientation about the other rotational axes (i.e., roll and pitch). In Isaac Sim, the average roll angle was $0.01^\circ$, which was close to zero, whereas in physical robot testing, it was approximately $-1^\circ$, indicating a slight tilt. This offset in physical robot testing was influenced primarily by the rigging configuration rather than by the guiding process itself. For the pitch, the robot's pulling force induced a slight tilt in the load. As the robot pulled the load in one direction, the load tended to lean toward the direction of the applied force.

At the final placement, the mean yaw errors decreased to $0.54^\circ$ in simulation and $1.10^\circ$ in physical robot testing compared with the moving phase. The average maximum point deviation $D_{\mathrm{max}}$ was also smaller than during the moving phase, reaching 1.61 cm and 3.81 cm in simulation and physical robot testing. For applications requiring direct assembly by crane, such as precast concrete and steel erection, the allowable placement tolerances are considerably tight. For precast concrete, placement tolerances of 2.54 cm (1 in.) or less are required \cite{ref_55}. Modular construction assembly may require tolerances of 0.5--1 cm \cite{ref_56}, while steel erection may require tolerances of 0.6--0.8 cm \cite{ref_57}. Although the achievable placement accuracy may vary with the scale of crane operations, the observed $D_{\mathrm{max}}$ values in simulation (1.61 cm) and physical robot testing (3.81 cm) are on the order of a few centimeters, comparable to some of the placement tolerances required in construction practice. Although there is room for further improvement, the results demonstrate the potential of guiding load placement using only a general-purpose mobile robot, without requiring specialized load-guiding devices.

As with the moving phase, direct comparison of final placement accuracy with previous studies is challenging. Several previous studies on load placement have reported placement errors of a few millimeters by coordinating multiple fixed-base robotic arms with cranes to install structural components \cite{ref_35}. This difference may be attributed in part to the fixed base of robotic arms, which eliminates the need for continuous self-localization. Furthermore, robotic arms typically offer substantially higher motion control precision than mobile robots' movement \cite{ref_58}. However, fixed-base robotic arms have clear limitations. They must be set up for each component placement and are difficult to use for guiding loads during transportation. Our mobile robot-based approach enables load guiding during both transportation and precise positioning without requiring separate equipment installation for each component. With these advantages, the achieved average yaw error of $1.10^\circ$ and average maximum point deviation of 3.81 cm demonstrate the promising potential of the proposed approach. Like the moving phase, future research should investigate how errors vary with longer structural components used on actual construction sites.

Figure ~\ref{fig_13} illustrates the distribution of errors at final placement. Several factors may have contributed to the differences in final placement accuracy between the simulation and physical robot testing. In Isaac Sim, sources of error such as localization inaccuracies and improper rigging are virtually absent during precision lowering. However, the difference in yaw interlock thresholds was likely a major contributing factor. In the last of the four lowering stages, the yaw error threshold for the crane interlock was set to $0.5^\circ$ in Isaac Sim and $3^\circ$ in physical robot testing. In physical robot testing, setting the threshold to $0.5^\circ$ resulted in a substantially longer time to complete the lowering process. The threshold of $0.5^\circ$ was difficult to consistently satisfy because the robot's walking motion induced a certain degree of load oscillation. This may also be partly attributed to the Go2's walking gait, which involves frequent, short steps. In the current study, rope tension is controlled solely through the robot's locomotion. Future work could explore stopping the robot's walking immediately before final placement and using subtle body motions, such as pitching the robot's body downward or upward and slightly twisting sideways, to achieve finer control of rope tension and potentially enable tighter yaw interlock thresholds. This could further improve final placement accuracy in physical robot testing.

This study demonstrates the potential of using a general-purpose mobile robot for crane-suspended load guiding. In particular, given the limited research on load guiding using a general-purpose mobile robot, this study established a planning and control framework for load guiding and demonstrated its effectiveness. Beyond simply reducing errors, several aspects require further investigation before the proposed approach can be deployed on construction sites. 

First, testing with larger and heavier loads and corresponding modifications to the control strategy are needed. The loads tested in this study weighed only a few tens of kilograms, whereas structural components transported by cranes on construction sites can weigh hundreds of kilograms to several tons. This increases the forces that the robot must withstand and, under certain conditions, the inertia of the load may cause the robot itself to be dragged. Second, further testing is needed with larger cranes and loads suspended by longer ropes. In real-world applications such as tower crane operations, the rope connecting the crane to the load can be very long. Longer ropes may lead to larger translational deviations, requiring greater control effort during guiding to correct both translational and yaw errors. Third, testing under wind disturbances is needed. The current indoor testing excluded wind effects, so further testing is necessary to determine how effectively the mobile robot can suppress wind-induced load motion and where its limits lie. Fourth, the collaboration of multiple mobile robots warrants further investigation. Some load-guiding tasks are physically infeasible for a single robot. One example is correcting translational errors without inducing rotation of the load. This task requires pulling the load in the same direction from opposite sides. Using multiple mobile robots could enable more precise and finely controlled load-guiding operations. Finally, precise positioning onto the ground requires a perception system based on a separate ground-mounted camera instead of the camera mounted on the crane hook. In practice, even angular deviations of less than 1° can result in noticeable placement errors at the load’s extremities. Such small angular deviations are difficult to detect using the hook-mounted camera. These future research efforts could make load guiding using mobile robots more practical for deployment on construction sites.

\section{Conclusion}
\label{sec:Conclusion}

We propose a planning and control framework for autonomously guiding crane-suspended loads using a general-purpose mobile robot. In particular, the framework incorporates load orientation and the guiding zone into the planning process and proposes a controller tailored to the characteristics of load guiding, including the constraint that taglines can only transmit tensile forces, enabling accurate tracking of the load path and orientation during transportation and precise placement. We tested the framework in Isaac Sim and in the physical robot setup using a quadruped robot and a robotic arm acting as a crane, conducting 24 trials in each environment for a total of 48 trials. Notably, our framework demonstrated promising performance in physical robot testing. The framework generated a feasible path accounting for load orientation in all trials. During the moving stage, the load tracked the planned path and orientation with an average yaw error of $2.08^\circ$ and an average maximum point deviation of 4.16 cm. During final placement, the load was placed with an average yaw error of only $1.10^\circ$, an average center-of-mass position error of 2.84 cm, and an average maximum point deviation of 3.81 cm. The proposed framework addresses a remaining gap in crane automation by enabling autonomous load guiding, a task that has largely remained manual. By reducing the need for workers to operate near suspended loads and the labor required for load guiding, the proposed approach has the potential to improve both the safety and productivity of crane operations.

\section*{Declaration of generative AI and AI-based technologies in the writing process}

During this study, the authors used Claude (Anthropic) to assist with method development, coding, and software implementation, and ChatGPT (OpenAI) to revise the manuscript and improve its clarity and readability. After using these tools, the authors reviewed and edited the content as needed and take full responsibility for the content of the published article.

\bibliography{loadguiding}

\end{document}